\documentclass[11pt,a4paper]{article}
\usepackage[margin=1in]{geometry}
\usepackage[T1]{fontenc}
\usepackage{lmodern}
\usepackage{microtype}
\usepackage{graphicx}
\usepackage{amsmath,amssymb,amsthm,mathtools}
\usepackage[table]{xcolor}
\usepackage{array,multirow,float,siunitx}
\usepackage{setspace}
\usepackage{etoolbox,adjustbox}
\usepackage{caption}
\usepackage{enumitem}
\usepackage{placeins}
\usepackage[authoryear,round]{natbib}
\usepackage{hyperref}
\hypersetup{colorlinks=true,linkcolor=blue,citecolor=blue,urlcolor=blue,
  pdftitle={Bertsimas--Sim Optimized Cauchy Lasso Regression},
  pdfauthor={Maryam Abedini; Amir Hossein Ghatari; Jorge Mateu}}

\makeatletter
\renewcommand\section{\@startsection{section}{1}{\z@}%
  {-18pt plus -3pt minus -2pt}{8pt plus 2pt minus 1pt}%
  {\normalfont\LARGE\bfseries\raggedright\hyphenpenalty=10000\relax}}
\renewcommand\subsection{\@startsection{subsection}{2}{\z@}%
  {-14pt plus -2pt minus -1pt}{6pt plus 1pt}%
  {\normalfont\large\bfseries\raggedright\hyphenpenalty=10000\relax}}
\renewcommand\paragraph{\@startsection{paragraph}{4}{\z@}%
  {10pt plus 2pt minus 1pt}{-0.8em}%
  {\normalfont\normalsize\bfseries}}
\makeatother

\newcommand{\argmin}{\mathop{\mathrm{argmin}}}
\newtheorem{proposition}{Proposition}
\newtheorem{remark}{Remark}
\allowdisplaybreaks[0]
\appto\normalsize{%
  \setlength{\abovedisplayskip}{10pt plus 2pt minus 2pt}%
  \setlength{\belowdisplayskip}{10pt plus 2pt minus 2pt}%
  \setlength{\abovedisplayshortskip}{6pt plus 2pt minus 1pt}%
  \setlength{\belowdisplayshortskip}{8pt plus 2pt minus 1pt}%
}
\setlist[itemize]{topsep=6pt,itemsep=3pt,parsep=0pt,partopsep=0pt}

\BeforeBeginEnvironment{tabular}{\begin{adjustbox}{max width=\linewidth}}
\AfterEndEnvironment{tabular}{\end{adjustbox}}
\AtBeginEnvironment{table}{\singlespacing}
\AtBeginEnvironment{figure}{\singlespacing}
\AtBeginEnvironment{tabular}{%
  \fontsize{9}{11}\selectfont%
  \setlength{\tabcolsep}{3.5pt}%
  \setlength{\arrayrulewidth}{0.4pt}%
}
\AtBeginEnvironment{thebibliography}{\small\singlespacing}
\begin{document}
\vspace*{0.65cm}
\begingroup
\centering
\setstretch{1.10}

{\huge Bertsimas--Sim Optimized Cauchy Lasso Regression\par}

\vspace{0.4cm}

{\Large Maryam Abedini\textsuperscript{1},
Amir Hossein Ghatari\textsuperscript{2},
and Jorge Mateu\textsuperscript{3}\par}

\vspace{0.3cm}

{\normalsize
\begin{spacing}{1.10}

\textit{\textsuperscript{1}Department of Industrial Engineering 
and Operations, CentraleSup\'elec, 
Universit\'e Paris-Saclay, France}\\
\href{mailto:maryam.abedini@student-cs.fr}
{maryam.abedini@student-cs.fr}

\vspace{0.2cm}

\textit{\textsuperscript{2}Department of Statistics, 
Amirkabir University of Technology, Iran}\\
\href{mailto:a.h.ghatari@aut.ac.ir}
{a.h.ghatari@aut.ac.ir}

\vspace{0.2cm}

\textit{\textsuperscript{3}Department of Mathematics, 
Universitat Jaume I, Spain}\\
\href{mailto:mateu@uji.es}
{mateu@uji.es}

\par\end{spacing}}
\par\endgroup
\vspace{16pt}
\begin{spacing}{1.5}
\renewenvironment{abstract}{%
  \par{\centering\normalsize\bfseries Abstract\par}%
  \vspace{8pt}%
  \begin{list}{}{%
    \setlength{\leftmargin}{1.5em}%
    \setlength{\rightmargin}{1.5em}%
    \setlength{\topsep}{0pt}%
    \setlength{\partopsep}{0pt}%
    \setlength{\parsep}{0pt}%
    \setlength{\itemindent}{1.5em}%
  }\item\relax
  \normalsize
}{\end{list}}
\begin{abstract}
Sparse regression methods such as LASSO are widely used for simultaneous estimation and variable selection, but their effectiveness can be significantly reduced under heavy-tailed noise and the presence of outliers in the data. The recently proposed Cauchy LASSO Regression (CLR) model addresses the heavy-tailed setting by adding a negative log-likelihood loss derived from the Cauchy distribution. However, although CLR is well suited to modeling Cauchy-distributed errors, its formulation does not explicitly enhance robustness against outliers. Also, it uses some numerical methods that provide iterative approximations rather than a guaranteed exact global optimum. To address these limitations, we propose a new model, called Bertsimas--Sim-Optimized Cauchy LASSO Regression (BOCLR), that enhances robustness to outliers while preserving the ability to model Cauchy noise. We further investigate a suitable optimization algorithm for solving the proposed objective function and analyze its computational properties. The performance of BOCLR is evaluated using simulated and real-world datasets. The results show that the proposed method yields more robust and accurate estimates than previous approaches, particularly in scenarios involving heavy-tailed noise and outliers.
\end{abstract}

\vspace{10pt}
{\small\noindent\textbf{\textit{Keywords:}} Bertsimas--Sim framework, Cauchy regression, IPOPT, LASSO, \mbox{Robust optimization}\par}
\end{spacing}
\clearpage

\section{Introduction}

Penalized regression methods, such as the least absolute shrinkage and selection operator (LASSO) \citep{tibshirani1996regression}, are fundamental tools for high-dimensional data analysis. By augmenting the ordinary least squares objective with a penalty term---typically the $\ell_1$ norm---these methods simultaneously perform continuous shrinkage and automatic variable selection, effectively addressing issues of multicollinearity and model interpretability \citep{fan2001variable}. However, the performance of classical penalized models, which are often based on a squared error loss, deteriorates markedly in the presence of heavy-tailed errors or outliers. In such settings, the noise distribution is no longer Gaussian, and the resulting estimators can become inefficient and biased. A robust approach, therefore, requires two simultaneous adaptations: first, the assumed noise distribution in the model must be capable of capturing extreme events; and second, the objective function itself must be constructed to down-weigh the influence of aberrant observations, ensuring reliable inference under data manipulation.

The foundation of penalized regression was laid by \citet{hoerl1970ridge} with the introduction of ridge regression, which employs an $\ell_2$ penalty to combat collinearity. This idea was generalized in the 1990s; \citet{frank1993statistical} proposed bridge regression, and \citet{tibshirani1996regression} famously introduced the LASSO, which uses an $\ell_1$ penalty to achieve sparsity. Subsequent decades saw significant advancements, including the development of the elastic net \citep{zou2005regularization} and concave penalties like SCAD \citep{fan2001variable} and MCP \citep{zhang2010nearly} to reduce estimation bias. More recently, research has focused on adapting these frameworks to non-standard data, with contributions from authors such as \citet{fan2020statistical} and \citet{ghatari2024cauchy} exploring regularized regression in complex settings.

A powerful method for handling uncertainty is robust optimization, as formalized by \citet{bertsimas2004price}. Their approach, which models uncertain parameters within an ambiguity set, allows the decision-maker to control the degree of conservatism of the solution, trading off robustness against nominal performance. This philosophy is highly relevant for statistical modeling with heavy-tailed data. In the context of optimization under heavy-tailed distributions, \citet{delage2010distributionally} developed distributionally robust models, while \citet{deghosh2025robust} proposed Bayesian model averaging with heavy-tailed errors. Concurrently, robust regression methods have been specifically designed for heavy-tailed scenarios. For instance, \citet{sun2020adaptive} introduced an adaptive Huber regression, and \citet{adomaityte2024high} recently provided a sharp asymptotic characterization of M-estimators under heavy-tailed manipulation of both covariates and responses.

In recent years, the intersection of high-dimensional inference and heavy-tailed data has been a vibrant area of research. \citet{sasai2022robust} explored robust and sparse estimation with heavy-tailed noises, while \citet{lugosi2019mean} surveyed mean estimation and regression under heavy-tailed distributions. The work most closely related to ours is that of \citet{ghatari2024cauchy}, who proposed a LASSO regression model with Cauchy distributed noise using a negative log-likelihood loss. While this represents a significant step forward by directly modeling heavy tails, it primarily adopts a classical statistical estimation perspective. A key limitation of such purely likelihood-based approaches is that they often do not explicitly account for the optimization framework's ability to manage the trade-off between robustness and conservatism in a principled, tunable manner. Furthermore, the CLR model, while robust to heavy tails, does not incorporate mechanisms to control the level of conservatism when facing varying degrees of data manipulation.

In this paper, we address this gap by proposing a novel, coherent objective function for LASSO regression with Cauchy noise, termed the Bertsimas--Sim Optimized Cauchy Lasso Regression (BOCLR). Our method refines the existing Cauchy LASSO framework by explicitly integrating principles from robust optimization to control the level of conservatism and mitigate the impact of severe outliers. Unlike standard statistical treatments that primarily focus on estimation, we formulate the problem as a tractable optimization problem that can be solved using high-performance solvers. Specifically, we:
\begin{itemize}
    \item Develop a robust formulation of the Cauchy LASSO objective using the Bertsimas-Sim budgeted uncertainty framework;
    \item Derive the dual representation that yields a computationally tractable optimization problem;
    \item Implement the proposed model in Python and solve it with IPOPT\citep{wachter2006implementation}\footnote{Interior Point OPTimizer}.
    \item Demonstrate through extensive simulation studies and real-world applications that BOCLR outperforms existing methods in terms of variable selection accuracy and prediction error.
\end{itemize}
The remainder of this paper is structured as follows: Section 2 recalls the basic theoretical concepts and reviews the most relevant definitions from statistics and robust optimization. Section 3 details the theoretical aspects of our proposed BOCLR model, including the robust formulation and its dual representation. Section 4 presents the numerical studies, including simulation experiments and real data analyses. Finally, Section 5 concludes the paper with a discussion of our findings and directions for future research.

\section{Preliminaries}

\subsection{Linear Regression}

Linear regression is one of the most fundamental techniques in statistical modeling, used to model the relationship between a dependent variable and one or more independent variables. The standard form of the linear regression model is:
\begin{equation}
y_i = \mathbf{x}_i^T \boldsymbol{\beta} + \epsilon_i, \quad i = 1, \ldots, n \label{eq:linear_model}
\end{equation}
where \( y_i \) represents the observed response, \( \mathbf{x}_i \) is the \(p\)-dimensional vector of explanatory variables, \( \boldsymbol{\beta} = (\beta_1,\ldots,\beta_p)^T \) is the vector of regression coefficients, and \( \epsilon_i \) represents the error term. In classical linear regression, the errors are assumed to be independently and identically distributed as Gaussian with mean zero and constant variance \(\sigma^2\), i.e., \(\epsilon_i \sim \mathcal{N}(0, \sigma^2)\). Under this assumption, the ordinary least squares (OLS) estimator minimizes the sum of squared residuals:
\begin{equation}
\hat{\boldsymbol{\beta}}_{\text{OLS}} = \arg\min_{\boldsymbol{\beta}} \sum_{i=1}^{n} (y_i - \mathbf{x}_i^T \boldsymbol{\beta})^2. \label{eq:ols}
\end{equation}
The OLS estimator has desirable properties under Gaussianity, including being the best linear unbiased estimator (BLUE). However, in many practical scenarios, particularly with heavy-tailed noise, the assumption of Gaussianity becomes unrealistic. When the error distribution has heavier tails than the normal distribution, the OLS estimator loses efficiency and can be severely biased by outliers \citep{ghatari2024cauchy}. In such cases, alternative regression models that accommodate non-Gaussian error distributions are necessary for reliable inference.

\subsection{Penalized Regression and the Lasso}

Although linear regression provides a simple and powerful framework for modeling relationships, it suffers from significant limitations in the presence of multicollinearity among the explanatory variables. Multicollinearity inflates the variance of the estimated coefficients, leading to unstable estimates and reduced predictive performance. Additionally, when the number of predictors \(p\) is large, we often seek parsimonious models that include only the most relevant variables. To address these issues, penalized regression methods introduce regularization terms into the optimization problem, effectively controlling model complexity and stabilizing coefficient estimation.

Among penalized regression techniques, the Least Absolute Shrinkage and Selection Operator (LASSO) is one of the most influential and widely used methods. Originally introduced by \citet{tibshirani1996regression}, the LASSO simultaneously performs coefficient shrinkage and variable selection by imposing an \(\ell_1\)-norm penalty on the regression coefficients. The standard LASSO regression problem is formulated as:

\begin{equation}
\hat{\boldsymbol{\beta}}_{\text{lasso}} = \arg\min_{\boldsymbol{\beta} \in \mathbb{R}^p} \left\{ \frac{1}{2} \sum_{i=1}^{n} \left( y_i - \mathbf{x}_i^T \boldsymbol{\beta} \right)^2 + \lambda \|\boldsymbol{\beta}\|_1 \right\}, \label{eq:lasso}
\end{equation}

where \( \lambda \geq 0 \) is the regularization parameter controlling the trade-off between goodness of fit and sparsity, and \(\|\boldsymbol{\beta}\|_1 = \sum_{j=1}^{p} |\beta_j|\) is the \(\ell_1\) norm. The \(\ell_1\) penalty encourages many coefficients to shrink exactly to zero, resulting in a sparse and interpretable model structure. As \citet{tibshirani1996regression} demonstrated, this property distinguishes the LASSO from ridge regression, which uses an \(\ell_2\) penalty and does not yield exact zero coefficients.

The optimization problem in \eqref{eq:lasso} is convex but non-smooth due to the absolute value function in the penalty term. Consequently, it has no closed-form solution and must be solved using numerical optimization algorithms such as coordinate descent, least angle regression (LARS), or proximal gradient methods \citep{friedman2010regularization}.

\subsection{Cauchy Lasso Regression}

When the error distribution deviates from Gaussianity---particularly in the presence of heavy-tailed behavior---the squared error loss becomes inefficient and can produce biased estimates. The Cauchy distribution, as a special case of the \(\alpha\)-stable family with tail parameter \(\alpha = 1\), provides a natural model for heavy-tailed data due to its lack of finite moments and ability to capture extreme observations \citep{nolan2020univariate}.

Following the framework of \citet{ghatari2024cauchy}, we consider the linear regression model \eqref{eq:linear_model} where the errors follow a Cauchy distribution, i.e., \(\epsilon_i \sim C(0, \sigma)\) with scale parameter \(\sigma > 0\). Under this assumption, the response variable follows a Cauchy distribution conditional on the predictors:
\begin{equation}
y_i \sim C(\mathbf{x}_i^T \boldsymbol{\beta}, \sigma), \quad i = 1, \ldots, n. \label{eq:cauchy_model}
\end{equation}

The negative log-likelihood (NLL) function for this model is derived as follows. The probability density function of the Cauchy distribution is:
\begin{equation}
f(y_i | \mathbf{x}_i, \boldsymbol{\beta}, \sigma) = \frac{1}{\pi \sigma} \left(1 + \left(\frac{y_i - \mathbf{x}_i^T \boldsymbol{\beta}}{\sigma}\right)^2\right)^{-1} = \frac{\sigma}{\pi} \left(\sigma^2 + (y_i - \mathbf{x}_i^T \boldsymbol{\beta})^2\right)^{-1}. \label{eq:cauchy_pdf}
\end{equation}

Assuming independence across observations, the likelihood function is:
\begin{equation}
L(\boldsymbol{\beta}, \sigma | \mathbf{y}, \mathbf{X}) = \prod_{i=1}^{n} \frac{\sigma}{\pi} \left(\sigma^2 + (y_i - \mathbf{x}_i^T \boldsymbol{\beta})^2\right)^{-1} = \left(\frac{\sigma}{\pi}\right)^n \prod_{i=1}^{n} \left(\sigma^2 + (y_i - \mathbf{x}_i^T \boldsymbol{\beta})^2\right)^{-1}. \label{eq:cauchy_likelihood}
\end{equation}

Taking the negative logarithm yields:
\begin{equation}
-\log L(\boldsymbol{\beta}, \sigma | \mathbf{y}, \mathbf{X}) = n \log(\pi) - n \log(\sigma) + \sum_{i=1}^{n} \log\left(\sigma^2 + (y_i - \mathbf{x}_i^T \boldsymbol{\beta})^2\right). \label{eq:cauchy_nll_full}
\end{equation}

Since the constant term \(n \log(\pi)\) and the term \(-n \log(\sigma)\) do not affect the optimization with respect to \(\boldsymbol{\beta}\) (and can be handled separately for \(\sigma\)), the relevant loss function for coefficient estimation is:
\begin{equation}
h(\boldsymbol{\beta}; \mathbf{y}, \sigma) = \sum_{i=1}^{n} \log\left(\sigma^2 + (y_i - \mathbf{x}_i^T \boldsymbol{\beta})^2\right). \label{eq:cauchy_loss}
\end{equation}

\citet{ghatari2024cauchy} combined this loss with the LASSO penalty to propose the Cauchy LASSO Regression (CLR) objective function:
\begin{equation}
Q_{\text{CLR}}(\lambda, \boldsymbol{\beta}, \sigma) = \sum_{i=1}^{n} \log\left(\sigma^2 + (y_i - \mathbf{x}_i^T \boldsymbol{\beta})^2\right) + \lambda \sum_{j=1}^{p} |\beta_j|. \label{eq:clr_objective}
\end{equation}

The CLR model combines the robustness properties of the Cauchy distribution with the variable selection capabilities of the LASSO. As shown by \citet{ghatari2024cauchy}, this model performs well in the presence of heavy-tailed errors and effectively identifies relevant predictors while eliminating irrelevant ones. However, as we will discuss in Section 3, the CLR model does not explicitly incorporate mechanisms to control the degree of robustness against varying levels of data manipulation, which motivates our proposed BOCLR extension.

\subsection{Regularization Parameter Selection}

A crucial step in any penalized regression method is the selection of the regularization parameter \(\lambda\), which determines the complexity of the resulting model. Two common approaches for \(\lambda\) selection are cross-validation and information-based criteria \citep{ghatari2024cauchy}.

For the CLR model, \citet{ghatari2024cauchy} proposed using generalized information criteria (GIC) of the form:
\begin{equation}
\text{GIC}(\lambda) = \frac{1}{n}\left(G(\mathbf{y}, \hat{\boldsymbol{\beta}}_\lambda) + \kappa_n \cdot df_\lambda\right), \label{eq:gic_general}
\end{equation}

where \(G(\mathbf{y}, \hat{\boldsymbol{\beta}}_\lambda)\) is a measure of model fit, \(df_\lambda\) denotes the number of non-zero coefficients selected by the model (i.e., the degrees of freedom), and \(\kappa_n\) is a penalty term that depends on the sample size \(n\). When \(\kappa_n = 2\), we obtain the Akaike Information Criterion (AIC)-type criterion, and when \(\kappa_n = \log(n)\), we obtain the Bayesian Information Criterion (BIC)-type criterion.

For the CLR model, \citet{ghatari2024cauchy} defined these criteria as:
\begin{equation}
\text{AIC}(\lambda) = \frac{1}{n}\left(\sum_{i=1}^{n} \log\left(\hat{\sigma}_{\text{ML}}^2 + e_i^2\right) + 2 df_\lambda\right), \label{eq:aic_clr}
\end{equation}

\begin{equation}
\text{BIC}(\lambda) = \frac{1}{n}\left(\sum_{i=1}^{n} \log\left(\hat{\sigma}_{\text{ML}}^2 + e_i^2\right) + \log(n) df_\lambda\right), \label{eq:bic_clr}
\end{equation}

where \(e_i = y_i - \mathbf{x}_i^T \hat{\boldsymbol{\beta}}_\lambda\) are the residuals obtained from the fitted model with regularization parameter \(\lambda\), and \(\hat{\sigma}_{\text{ML}}\) is the maximum likelihood estimate of the scale parameter \(\sigma\), which must be obtained numerically as no closed-form expression exists. The optimal \(\lambda\) is then selected as the minimizer of the chosen criterion.

While these information criteria provide a systematic approach to model selection, they are inherently tied to the likelihood-based framework of the CLR model. In the following section, we propose an alternative formulation that embeds the Cauchy regression problem within a robust optimization framework, allowing for explicit control over the trade-off between robustness and conservatism.

\subsection{Robust Optimization: The Bertsimas and Sim Framework}

In recent years, robust optimization has become an important approach for decision-making under uncertainty. The foundational work of \citet{bertsimas2004price} and the comprehensive treatment by \citet{bertsimas2022robust} established a framework that has become standard in modern optimization practice.

The core idea of robust optimization is to protect the optimization model against the worst-case outcomes of uncertain parameters within a predefined uncertainty set. Unlike traditional stochastic approaches that require exact knowledge of probability distributions, robust optimization only assumes that the uncertain parameters belong to a bounded set \(\mathcal{U}\). The general robust counterpart of an optimization problem can be formulated as:
\begin{equation}
\min_{\mathbf{x}} \max_{\boldsymbol{\zeta} \in \mathcal{U}} f(\mathbf{x}, \boldsymbol{\zeta}) \quad \text{subject to} \quad g(\mathbf{x}, \boldsymbol{\zeta}) \leq 0, \quad \forall \boldsymbol{\zeta} \in \mathcal{U}, \label{eq:robust_general}
\end{equation}

where \(\mathbf{x}\) represents the decision variables, \(\boldsymbol{\zeta}\) denotes the uncertain parameters, and \(\mathcal{U}\) is a  prescribed uncertainty set \citep{bertsimas2004price}. The key insight of \citet{bertsimas2004price} is the careful construction of uncertainty sets that achieve two desirable properties: (1) the robust counterpart remains computationally tractable (often preserving the original problem's complexity class), and (2) the degree of conservatism can be explicitly controlled by the decision-maker.

For linear optimization problems with uncertain coefficients, \citet{bertsimas2004price} proposed the budgeted uncertainty set (also known as the "Bertsimas-Sim" set). Let each uncertain coefficient \(a_{ij}\) take values in the interval \([\bar{a}_{ij} - \hat{a}_{ij}, \bar{a}_{ij} + \hat{a}_{ij}]\), where \(\bar{a}_{ij}\) is the nominal value and \(\hat{a}_{ij} \geq 0\) is the maximum deviation. The budgeted uncertainty set is defined as:
\begin{equation}
\mathcal{U} = \left\{ \boldsymbol{\zeta} : |\zeta_{ij}| \leq 1, \sum_{j=1}^{p} |\zeta_{ij}| \leq \Gamma_i \text{ for each } i \right\}, \label{eq:bertsimas_set}
\end{equation}

where \(\zeta_{ij} = (a_{ij} - \bar{a}_{ij})/\hat{a}_{ij}\) are normalized deviations, and \(\Gamma_i\) is a parameter called the "budget of uncertainty" for constraint \(i\) that controls the level of conservatism. When \(\Gamma_i = 0\), we recover the nominal (deterministic) problem; when \(\Gamma_i = p_i\) (where \(p_i\) is the number of uncertain coefficients in constraint \(i\)), we obtain the most conservative solution that protects against all parameters simultaneously varying within their bounds. By adjusting \(\Gamma_i\) continuously between these extremes, the decision-maker can trade off between robustness and optimality in a principled manner \citep{bertsimas2004price}.

This framework is particularly relevant for statistical estimation problems with heavy-tailed data. In such settings, classical assumptions about the error distribution break down, and we require methods that remain reliable even when the data contain extreme observations. The robust optimization perspective suggests that we should seek estimators that perform well under the worst-case realization of the noise within a plausible set. This philosophy aligns naturally with the objectives of robust regression, where we aim to down-weight the influence of outliers while maintaining efficiency under the assumed model.

Recent work by \citet{wen2025cauchy} has demonstrated the effectiveness of Cauchy-based loss functions in robust regression settings, showing that the scale parameter of the Cauchy loss plays a crucial role in controlling robustness. However, their analysis remains within a purely statistical framework and does not leverage the full power of modern optimization techniques. The integration of robust optimization principles with Cauchy regression offers a promising avenue for developing estimators that are both theoretically grounded and computationally tractable.

\section{Bertsimas--Sim Optimized Cauchy Lasso Regression (BOCLR)}

In this section, we develop the Bertsimas--Sim Optimized Cauchy Lasso Regression (BOCLR) model, which integrates the robust optimization framework of \citet{bertsimas2004price} with the Cauchy LASSO regression proposed by \citet{ghatari2024cauchy}. Our goal is to construct an estimator that not only accommodates heavy-tailed errors through the Cauchy likelihood but also controls the balance between robustness and conservatism through an adjustable uncertainty budget.

\subsection{Problem Setup}

The CLR objective is robust to heavy-tailed or outlying \emph{responses} through the Cauchy log-loss, but it does not explicitly protect the estimator against uncertainty in the \emph{covariates}. In many practical applications, the entries of the design matrix may be affected by measurement error, recording noise, or contamination. To account for this source of uncertainty, we incorporate the Bertsimas--Sim budgeted uncertainty framework into CLR.

Let $\bar{\mathbf x}_i=(\bar x_{i1},\dots,\bar x_{ip})^\top$ denote the nominal covariate vector for observation $i$, and suppose that the actual covariate vector is
\[
\bar{\mathbf x}_i+\boldsymbol{\delta}_i,
\]
where $\boldsymbol{\delta}_i\in\mathbb{R}^p$ is an unknown perturbation vector. We adopt a row-wise uncertainty model, meaning that each observation $i$ has its own uncertainty set.

For each $i=1,\dots,n$, let $d_{ij}\ge 0$ denote an upper bound on the perturbation magnitude of covariate $j$ in observation $i$, and let $\Gamma_i\in[0,p]$ be the associated budget of uncertainty. We define the Bertsimas--Sim uncertainty set by
\begin{equation}
\mathcal U_i(\Gamma_i)
=
\left\{
\boldsymbol{\delta}_i\in\mathbb{R}^p
:
\exists \mathbf z_i\in[0,1]^p
\text{ such that }
|\delta_{ij}|\le d_{ij} z_{ij}\ \forall j,
\quad
\sum_{j=1}^p z_{ij}\le \Gamma_i
\right\}.
\label{eq:Ui}
\end{equation}
A common special case is $\Gamma_i\equiv \Gamma$ for all $i$. This formulation means that each perturbation component is individually bounded, while the total amount of simultaneous deviation within a row is controlled by $\Gamma_i$. Consequently, $\Gamma_i$ determines the level of conservatism: smaller values produce solutions closer to the nominal CLR estimator, whereas larger values yield estimators that are more robust against adverse covariate contamination.

For notational convenience, define the Cartesian product uncertainty set
\begin{equation}
\mathcal U
:=
\mathcal U_1(\Gamma_1)\times\cdots\times \mathcal U_n(\Gamma_n).
\label{eq:U_product}
\end{equation}

The above formulation assumes that uncertainty is separable across rows. In other words, the perturbation affecting observation $i$ is chosen independently from the perturbation affecting observation $i'$. This separability is important because it allows the robust objective to decompose observation-by-observation.

Define the nominal residual
\begin{equation}
r_i(\boldsymbol{\beta})
=
y_i-\bar{\mathbf x}_i^\top\boldsymbol{\beta},
\label{eq:nominal_residual}
\end{equation}
and the perturbed residual
\begin{equation}
\tilde r_i(\boldsymbol{\beta},\boldsymbol{\delta}_i)
=
y_i-(\bar{\mathbf x}_i+\boldsymbol{\delta}_i)^\top\boldsymbol{\beta}
=
r_i(\boldsymbol{\beta})-\boldsymbol{\delta}_i^\top\boldsymbol{\beta}.
\label{eq:perturbed_residual}
\end{equation}

Let $\underline{\sigma}>0$ be a small prescribed lower bound used to ensure numerical well-posedness of the joint optimization over the Cauchy scale parameter. Then the robust BOCLR model is
\begin{equation}
\min_{\boldsymbol{\beta}\in\mathbb{R}^p,\ \sigma\ge \underline{\sigma}}
\left\{
-n\log(\sigma)
+
\lambda \|\boldsymbol{\beta}\|_1
+
\max_{\Delta\in\mathcal U}
\sum_{i=1}^n
\log\!\left(
\sigma^2+\tilde r_i(\boldsymbol{\beta},\boldsymbol{\delta}_i)^2
\right)
\right\},
\label{eq:boclr_minmax_global}
\end{equation}
where $\Delta=(\boldsymbol{\delta}_1,\dots,\boldsymbol{\delta}_n)$.

Because the uncertainty set factors row-wise and the objective is separable across observations for fixed $(\boldsymbol{\beta},\sigma)$, \eqref{eq:boclr_minmax_global} is equivalently written as
\begin{equation}
\min_{\boldsymbol{\beta}\in\mathbb{R}^p,\ \sigma\ge \underline{\sigma}}
\left\{
-n\log(\sigma)
+
\lambda \|\boldsymbol{\beta}\|_1
+
\sum_{i=1}^n
\max_{\boldsymbol{\delta}_i\in \mathcal U_i(\Gamma_i)}
\log\!\left(
\sigma^2+
\bigl(
y_i-(\bar{\mathbf x}_i+\boldsymbol{\delta}_i)^\top\boldsymbol{\beta}
\bigr)^2
\right)
\right\}.
\label{eq:boclr_minmax}
\end{equation}

This formulation has a clear min--max interpretation. For fixed $(\boldsymbol{\beta},\sigma)$, the inner maximization selects the worst admissible perturbation of the covariates for each observation, while the outer minimization chooses the regression coefficients and scale parameter that perform best under these worst-case perturbations. Thus, the estimator is designed to remain stable not only under heavy-tailed response noise, but also under bounded covariate uncertainty.

\begin{remark}
The Cauchy likelihood provides robustness with respect to extreme or heavy-tailed \emph{response} errors, whereas the uncertainty set \eqref{eq:Ui} provides robustness with respect to perturbations in the \emph{covariates}. These are conceptually different sources of robustness. The former addresses outliers or heavy tails in $y_i$, while the latter addresses measurement error or contamination in $\mathbf x_i$.
\end{remark}

\subsection{Exact worst-case reformulation}

The key step is to robustify the \emph{magnitude} of the residual rather than its signed value.

For fixed $\boldsymbol{\beta}$, define the protection function
\begin{equation}
\phi_i(\boldsymbol{\beta})
:=
\max_{\boldsymbol{\delta}_i\in\mathcal U_i(\Gamma_i)}
|\boldsymbol{\delta}_i^\top \boldsymbol{\beta}|.
\label{eq:phi_definition}
\end{equation}
Since $\mathcal U_i(\Gamma_i)$ is compact, convex, and symmetric with respect to sign changes, the scalar set
\[
\left\{
\boldsymbol{\delta}_i^\top\boldsymbol{\beta}
:
\boldsymbol{\delta}_i\in\mathcal U_i(\Gamma_i)
\right\}
\]
is an interval of the form $[-\phi_i(\boldsymbol{\beta}),\,\phi_i(\boldsymbol{\beta})]$.

\begin{proposition}
For every $i$ and every fixed $(\boldsymbol{\beta},\sigma)$ with $\sigma\ge\underline{\sigma}>0$,
\begin{equation}
\max_{\boldsymbol{\delta}_i\in\mathcal U_i(\Gamma_i)}
\log\!\left(
\sigma^2+
\bigl(
r_i(\boldsymbol{\beta})-\boldsymbol{\delta}_i^\top \boldsymbol{\beta}
\bigr)^2
\right)
=
\log\!\left(
\sigma^2+
\bigl(
|r_i(\boldsymbol{\beta})|+\phi_i(\boldsymbol{\beta})
\bigr)^2
\right).
\label{eq:exact_wc_loss}
\end{equation}
\end{proposition}

\begin{proof}
Since the logarithm is strictly increasing on $(0,\infty)$, it suffices to maximize
\[
\bigl(
r_i(\boldsymbol{\beta})-\boldsymbol{\delta}_i^\top\boldsymbol{\beta}
\bigr)^2.
\]
By symmetry and convexity of $\mathcal U_i(\Gamma_i)$, the scalar
\[
t_i=\boldsymbol{\delta}_i^\top\boldsymbol{\beta}
\]
ranges over the interval $[-\phi_i(\boldsymbol{\beta}),\,\phi_i(\boldsymbol{\beta})]$. Therefore,
\[
\max_{\boldsymbol{\delta}_i\in\mathcal U_i(\Gamma_i)}
\bigl(
r_i(\boldsymbol{\beta})-\boldsymbol{\delta}_i^\top\boldsymbol{\beta}
\bigr)^2
=
\max_{t_i\in[-\phi_i(\boldsymbol{\beta}),\,\phi_i(\boldsymbol{\beta})]}
(r_i(\boldsymbol{\beta})-t_i)^2
=
\bigl(
|r_i(\boldsymbol{\beta})|+\phi_i(\boldsymbol{\beta})
\bigr)^2.
\]
Applying the logarithm to both sides yields \eqref{eq:exact_wc_loss}.
\end{proof}

As a consequence, \eqref{eq:boclr_minmax} is exactly equivalent to
\begin{equation}
\min_{\boldsymbol{\beta}\in\mathbb{R}^p,\ \sigma\ge \underline{\sigma}}
\left\{
-n\log(\sigma)
+
\lambda \|\boldsymbol{\beta}\|_1
+
\sum_{i=1}^n
\log\!\left(
\sigma^2+
\bigl(
|r_i(\boldsymbol{\beta})|+\phi_i(\boldsymbol{\beta})
\bigr)^2
\right)
\right\}.
\label{eq:boclr_exact}
\end{equation}

\begin{remark}
It is important not to replace the robust loss by
\[
\log\!\left(
\sigma^2+
\bigl(
r_i(\boldsymbol{\beta})-\phi_i(\boldsymbol{\beta})
\bigr)^2
\right),
\]
because this is not the exact worst-case counterpart of \eqref{eq:boclr_minmax}. The correct counterpart depends on $|r_i(\boldsymbol{\beta})|+\phi_i(\boldsymbol{\beta})$.
\end{remark}

\subsection{Dual representation of the protection function}

The robust formulation derived in the previous subsection still contains the protection term $\phi_i(\boldsymbol{\beta})$, which measures the worst-case effect of admissible perturbations in the covariates of observation $i$. In order to obtain a tractable deterministic reformulation, we now derive an equivalent dual representation of this quantity.

Recall that
\begin{equation}
\phi_i(\boldsymbol{\beta})
:=
\max_{\boldsymbol{\delta}_i\in\mathcal U_i(\Gamma_i)}
|\boldsymbol{\delta}_i^\top \boldsymbol{\beta}|.
\label{eq:phi_definition_repeated}
\end{equation}
Under the Bertsimas--Sim budgeted uncertainty structure, this protection function can be written as the optimal value of a linear program. Specifically, for each fixed observation $i$, we may express $\phi_i(\boldsymbol{\beta})$ as
\begin{equation}
\phi_i(\boldsymbol{\beta})
=
\max_{\mathbf z_i}
\left\{
\sum_{j=1}^p d_{ij}|\beta_j|\, z_{ij}
:
\sum_{j=1}^p z_{ij}\le \Gamma_i,\quad
0\le z_{ij}\le 1,\ \ j=1,\dots,p
\right\}.
\label{eq:phi_primal}
\end{equation}
Here, the variable $z_{ij}$ indicates the extent to which the $j$th perturbation component is activated in the worst-case scenario. The budget constraint $\sum_{j=1}^p z_{ij}\le \Gamma_i$ limits the total simultaneous deviation, while the bounds $0\le z_{ij}\le 1$ ensure that no component exceeds its prescribed deviation level.

Equation \eqref{eq:phi_primal} is a linear optimization problem, and its dual can be written explicitly. To the budget constraint
\[
\sum_{j=1}^p z_{ij}\le \Gamma_i
\]
we associate a dual variable $\pi_i\ge 0$, and to each upper-bound constraint
\[
z_{ij}\le 1,\qquad j=1,\dots,p,
\]
we associate a dual variable $s_{ij}\ge 0$. The nonnegativity conditions $z_{ij}\ge 0$ remain sign restrictions on the primal variables and therefore do not require separate dual variables in the standard LP duality framework.

With these dual variables, the dual problem becomes
\begin{equation}
\phi_i(\boldsymbol{\beta})
=
\min_{\pi_i\ge 0,\ s_{ij}\ge 0}
\left\{
\Gamma_i \pi_i+\sum_{j=1}^p s_{ij}
:
\pi_i+s_{ij}\ge d_{ij}|\beta_j|,
\quad j=1,\dots,p
\right\}.
\label{eq:phi_dual}
\end{equation}
Thus, the worst-case perturbation effect can be represented without an explicit inner maximization. In this dual formulation, $\pi_i$ captures the common cost associated with the uncertainty budget $\Gamma_i$, whereas the variables $s_{ij}$ account for feature-specific protection beyond that common budget level.

To obtain an equivalent single-level model, we next remove the remaining absolute values and nested terms by introducing auxiliary variables. Specifically, we let:
\begin{itemize}
    \item $t_j$ represent $|\beta_j|$,
    \item $u_i$ represent $|r_i(\boldsymbol{\beta})|$,
    \item $q_i$ represent $\phi_i(\boldsymbol{\beta})$.
\end{itemize}

The relation $t_j=|\beta_j|$ is enforced through the standard epigraph constraints
\begin{equation}
t_j \ge \beta_j,\qquad t_j\ge -\beta_j,
\qquad j=1,\dots,p.
\label{eq:t_linearization}
\end{equation}
Similarly, since
\[
r_i(\boldsymbol{\beta})=y_i-\bar{\mathbf x}_i^\top\boldsymbol{\beta},
\]
the absolute residual magnitude is represented by
\begin{equation}
u_i \ge y_i-\bar{\mathbf x}_i^\top\boldsymbol{\beta},
\qquad
u_i \ge -\bigl(y_i-\bar{\mathbf x}_i^\top\boldsymbol{\beta}\bigr),
\qquad i=1,\dots,n.
\label{eq:u_linearization}
\end{equation}
Finally, to represent the protection function, we impose
\begin{equation}
q_i \ge \Gamma_i \pi_i+\sum_{j=1}^p s_{ij},
\qquad
\pi_i+s_{ij}\ge d_{ij}t_j,
\qquad i=1,\dots,n,\ \ j=1,\dots,p.
\label{eq:q_linearization}
\end{equation}
These constraints ensure that $q_i$ is at least as large as the dual representation of $\phi_i(\boldsymbol{\beta})$.

Because the BOCLR objective is increasing in $t_j$, $u_i$, and $q_i$, these auxiliary variables attain their smallest feasible values at optimality. Consequently, in the optimal solution one has
\[
t_j=|\beta_j|,
\qquad
u_i=|r_i(\boldsymbol{\beta})|,
\qquad
q_i=\phi_i(\boldsymbol{\beta}),
\]
so the reformulation is exact rather than conservative.

\subsection{Equivalent single-level formulation}

Combining \eqref{eq:boclr_exact}--\eqref{eq:q_linearization}, we obtain the following equivalent single-level formulation:
\begin{align}
\min_{\substack{
\boldsymbol{\beta}\in\mathbb{R}^p,\ \sigma\ge \underline{\sigma}\\
\mathbf t\ge 0,\ \mathbf u\ge 0,\ \mathbf q\ge 0,\ \boldsymbol{\pi}\ge 0,\ \mathbf s\ge 0
}}
\quad
&
-n\log(\sigma)
+
\lambda\sum_{j=1}^p t_j
+
\sum_{i=1}^n
\log\!\left(
\sigma^2+(u_i+q_i)^2
\right)
\label{eq:boclr_singlelevel}
\\[0.4em]
\text{subject to}\quad
&
u_i \ge y_i-\bar{\mathbf x}_i^\top\boldsymbol{\beta},
\qquad i=1,\dots,n,
\nonumber\\
&
u_i \ge -\bigl(y_i-\bar{\mathbf x}_i^\top\boldsymbol{\beta}\bigr),
\qquad i=1,\dots,n,
\nonumber\\
&t_j \ge \beta_j,
\qquad j=1,\dots,p,
\nonumber\\
&t_j \ge -\beta_j,
\qquad j=1,\dots,p,
\nonumber\\
&q_i \ge \Gamma_i \pi_i+\sum_{j=1}^p s_{ij},
\qquad i=1,\dots,n,
\nonumber\\
&\pi_i+s_{ij}\ge d_{ij} t_j,
\qquad i=1,\dots,n,\ \ j=1,\dots,p.
\nonumber
\end{align}

Because the objective in \eqref{eq:boclr_singlelevel} is increasing in each of $u_i$, $q_i$, and $t_j$, the auxiliary variables attain their smallest feasible values at optimality. Hence, at any optimal solution, one has
\[
u_i=|r_i(\boldsymbol{\beta})|,
\qquad
t_j=|\beta_j|,
\qquad
q_i=\phi_i(\boldsymbol{\beta}),
\]
and the formulation is exact.

Formulation \eqref{eq:boclr_singlelevel} is mathematically consistent and preserves the intended meaning of the Bertsimas--Sim budget of uncertainty. When $\Gamma_i=0$ for all $i$, the uncertainty set collapses to $\{\mathbf 0\}$ row-wise, and the model reduces to the nominal CLR formulation. Likewise, if $d_{ij}=0$ for all $i,j$, the model is nominal for every value of $\Gamma_i$.

\section{Model selection and optimization}\label{sec:optimization}

\subsection{Choosing \texorpdfstring{$d_{ij}$}{dij}, \texorpdfstring{$\lambda$}{lambda}, and \texorpdfstring{$\Gamma$}{Gamma}}

In BOCLR, three modeling ingredients affect the final estimator: the deviation bounds $d_{ij}$, the LASSO regularization parameter $\lambda$, and the uncertainty budget $\Gamma$ (or the vector $\boldsymbol{\Gamma}$).

The bounds $d_{ij}$ quantify the admissible perturbation size in each covariate entry. When measurement tolerances are available, they may be specified directly from domain knowledge. In the absence of explicit external information, a convenient data-driven specification is
\[
d_{ij} = \rho_j \hat s_j,
\]
where $\hat s_j$ is a feature-specific scale estimate and $\rho_j\ge 0$ is a user-chosen contamination factor. This separates the role of scale calibration from the role of the uncertainty budget.

After fixing $d_{ij}$, the remaining tuning parameters $\lambda$ and $\Gamma$ control sparsity and conservatism, respectively. Let
\[
\Lambda=\{\lambda_1,\dots,\lambda_L\},
\qquad
\mathcal G=\{\Gamma_1,\dots,\Gamma_G\}
\]
be candidate grids. A practical strategy is to solve \eqref{eq:boclr_singlelevel} for each pair $(\lambda,\Gamma)\in \Lambda\times \mathcal G$ and select the best pair using cross-validation or a generalized information criterion.

\paragraph{Cross-validation.}
A natural choice is to evaluate out-of-sample predictive Cauchy loss on nominal validation data:
\begin{equation}
\mathrm{CV}(\lambda,\Gamma)
=
\frac{1}{K}
\sum_{k=1}^K
\frac{1}{|V_k|}
\sum_{i\in V_k}
\left[
-\log\!\bigl(\hat{\sigma}_{\lambda,\Gamma}^{(-k)}\bigr)
+
\log\!\left(
\bigl(\hat{\sigma}_{\lambda,\Gamma}^{(-k)}\bigr)^2
+
\bigl(y_i-\bar{\mathbf x}_i^\top \hat{\boldsymbol{\beta}}_{\lambda,\Gamma}^{(-k)}\bigr)^2
\right)
\right],
\label{eq:cv}
\end{equation}
where $(\hat{\boldsymbol{\beta}}_{\lambda,\Gamma}^{(-k)},\hat{\sigma}_{\lambda,\Gamma}^{(-k)})$ are estimated on the training folds excluding validation fold $V_k$. One then selects
\begin{equation}
(\lambda^\star,\Gamma^\star)
=
\argmin_{(\lambda,\Gamma)\in \Lambda\times\mathcal G}
\mathrm{CV}(\lambda,\Gamma).
\label{eq:best_cv}
\end{equation}

\paragraph{Information criteria.}
Because BOCLR is a robustified objective rather than a pure likelihood model, it is more precise to refer to information-criterion analogues as \emph{GIC-like} scores rather than exact AIC/BIC. A generic form is
\begin{equation}
\mathrm{GIC}_{\kappa_n}(\lambda,\Gamma)
=
\frac{1}{n}
\left[
-n\log(\hat{\sigma}_{\lambda,\Gamma})
+
\sum_{i=1}^n
\log\!\left(
\hat{\sigma}_{\lambda,\Gamma}^2
+
\hat r_i(\lambda,\Gamma)^2
\right)
+
\kappa_n\, df_{\lambda,\Gamma}
\right],
\label{eq:gic_boclr}
\end{equation}
where $\hat r_i(\lambda,\Gamma)=y_i-\bar{\mathbf x}_i^\top \hat{\boldsymbol{\beta}}_{\lambda,\Gamma}$ and $df_{\lambda,\Gamma}$ is typically taken to be the number of nonzero regression coefficients. If desired, one may count the scale parameter explicitly by using $df_{\lambda,\Gamma}+1$. Typical choices are $\kappa_n=2$ and $\kappa_n=\log n$.

\section{Numerical Studies}
In this section, we evaluate the performance of the proposed \textsc{BOCLR} model through a series of simulated and real datasets.

\subsection{Simulation}

In the simulation Study, We compare our method with two competing approaches: the classical \emph{Cauchy LASSO Regression} (\textsc{Clr}) proposed by \citet{ghatari2024cauchy}, and the \textsc{Nor} method introduced by \citet{nolan2013linear}, which is a regression technique specifically designed for heavy-tailed distributions.

To generate the data, we consider the following linear regression model:
\begin{equation}
y_i = \mathbf{x}_i^T \boldsymbol{\beta} + \varepsilon_i, \quad i = 1, \ldots, n,
\label{eq:sim_model}
\end{equation}
where the covariate vectors are generated from a multivariate normal distribution:
\begin{equation}
\mathbf{x}_i \sim \mathcal{N}_p(\mathbf{0}, \boldsymbol{\Gamma}), \qquad 
\boldsymbol{\Gamma} = \left[\rho^{|k-j|}\right]_{p \times p}, \quad k, j = 1, \ldots, p,
\label{eq:cov_structure}
\end{equation}
with \( p = 10 \) and \( \rho \in \{0.25, 0.5, 0.75\} \). The parameter \( \rho \) controls the degree of collinearity among the predictors, where \( \rho = 0.25 \) represents low correlation among the covariates, \( \rho = 0.5 \) corresponds to moderate correlation, and \( \rho = 0.75 \) represents highly correlated data. This choice allows us to evaluate the performance of the proposed method across a wide range of dependency structures commonly encountered in real-world applications.
The error terms are independently drawn from a standard Cauchy distribution:
\begin{equation}
\varepsilon_i \sim \mathcal{C}(0, 1).
\label{eq:error_dist}
\end{equation}

The true regression coefficient vector is set to
\begin{equation}
\boldsymbol{\beta} = (2, 2, 2, 0, 0, 0, 0, 0, 0, 0)^T,
\label{eq:true_beta}
\end{equation}
which implies that only the first three covariates are relevant (signal variables), while the remaining six are irrelevant (noise variables).

For each combination of \( \rho \) and sample size \( n \in \{100, 200\} \), we generate \( 100 \) independent training datasets. Additionally, a fixed test dataset of size \( n_{\text{test}} = 30 \) is generated for evaluating prediction performance. This yields nine different experimental scenarios in total.

To select the tuning parameters \( \lambda \) and \( \Gamma \) for \textsc{BOCLR}, we employ a grid search combined with BIC, as described in Section~3.5. Note that \(\Gamma\) is selected from the grid \(\{0, 0.5, 1, 2, 3, 4\}\)  allowing the model to adaptively control the level of conservatism based on the underlying data quality.
 For \textsc{Clr} and \textsc{Nor}, we follow the original authors' recommendations for parameter selection. 

Now, we present the simulation results comparing the performance of the proposed \textsc{BOCLR} method against \textsc{Clr} and \textsc{Nor} across the nine experimental scenarios. Two sets of metrics are considered for evaluation:

- (1) variable selection accuracy, measured by True Positive Rate (TPR) and False Positive Rate (FPR),

- (2) The prediction performance is measured using the Mean Squared Error (MSE) and Mean Absolute Error (MAE) on the test data. Let \(\hat{y}_i\) denote the predicted value for observation \(i\) obtained from the fitted model, and let \(y_i\) be the corresponding true response. The prediction error for the \(i\)-th observation is defined as \(e_i = \hat{y}_i - y_i\). The MSE and MAE are then computed as
\begin{equation}
\text{MSE} = \frac{1}{n_{\text{test}}} \sum_{i=1}^{n_{\text{test}}} e_i^2,
\qquad
\text{MAE} = \frac{1}{n_{\text{test}}} \sum_{i=1}^{n_{\text{test}}} |e_i|.
\label{eq:pred_metrics}
\end{equation}

 For each combination of sample size \(n \in \{100, 200\}\), correlation level \(\rho \in \{0.25, 0.5, 0.75\}\), and manipulation scenario, we report the averaged results over 1000 replications. Three manipulation scenarios are considered: Clean (data generated without any outliers), Moderate (data contaminated with \(5\%\) outliers), and Severe (data contaminated with \(10\%\) outliers).

Table~\ref{tab:tpr} presents the TPR and FPR values for BOCLR, CLR, and NOR, providing a direct comparison of their variable selection accuracy under different sample sizes, correlation levels, and manipulation scenarios.

\begin{table}[!htbp]
	\centering
	
	\caption{TPR and FPR values across different simulation scenarios.}
	\label{tab:tpr}

	\definecolor{headergray}{gray}{0.78}
	\definecolor{subheadergray}{gray}{0.88}
	\definecolor{boclrgray}{gray}{0.97}
	\definecolor{tprgray}{gray}{0.94}
	\definecolor{fprgray}{gray}{0.91}
	\definecolor{gridgray}{gray}{0.72}
	
	{
		\arrayrulecolor{gridgray}
		
		\begin{tabular}{
				|>{\centering\arraybackslash}m{0.75cm}
				|>{\centering\arraybackslash}m{1.00cm}
				|>{\centering\arraybackslash}m{1.65cm}
				|>{\columncolor{boclrgray}\centering\arraybackslash}m{1.35cm}
				|>{\columncolor{tprgray}\centering\arraybackslash}m{1.35cm}
				|>{\columncolor{tprgray}\centering\arraybackslash}m{1.35cm}
				|>{\columncolor{boclrgray}\centering\arraybackslash}m{1.35cm}
				|>{\columncolor{fprgray}\centering\arraybackslash}m{1.35cm}
				|>{\columncolor{fprgray}\centering\arraybackslash}m{1.35cm}|
			}
			
			\hline
			
			\cellcolor{headergray}
			&
			\cellcolor{headergray}
			&
			\cellcolor{headergray}
			&
			\multicolumn{3}{c|}{\cellcolor{headergray}\textbf{TPR}}
			&
			\multicolumn{3}{c|}{\cellcolor{headergray}\textbf{FPR}}
			\\
			
			\cline{4-9}
			
			\cellcolor{headergray}
			\multirow{-2}{*}{\textbf{$n$}}
			&
			\cellcolor{headergray}
			\multirow{-2}{*}{\textbf{$\rho$}}
			&
			\cellcolor{headergray}
			\multirow{-2}{*}{\textbf{MP}}
			&
			\cellcolor{subheadergray}\textbf{BOCLR}
			&
			\cellcolor{subheadergray}\textbf{CLR}
			&
			\cellcolor{subheadergray}\textbf{NOR}
			&
			\cellcolor{subheadergray}\textbf{BOCLR}
			&
			\cellcolor{subheadergray}\textbf{CLR}
			&
			\cellcolor{subheadergray}\textbf{NOR}
			\\
			
			\hline
			
			
			\multirow{9}{*}{100}
			&
			\multirow{3}{*}{0.25}
			&
			Clean
			&
			1.000
			&
			0.860
			&
			1.000
			&
			0.110
			&
			0.214
			&
			1.000
			\\
			\cline{3-9}
			
			&
			&
			Moderate
			&
			1.000
			&
			0.860
			&
			1.000
			&
			0.143
			&
			0.243
			&
			1.000
			\\
			\cline{3-9}
			
			&
			&
			Severe
			&
			0.962
			&
			0.847
			&
			1.000
			&
			0.172
			&
			0.266
			&
			1.000
			\\
			\cline{2-9}
			
			
			&
			\multirow{3}{*}{0.50}
			&
			Clean
			&
			0.978
			&
			0.887
			&
			1.000
			&
			0.095
			&
			0.169
			&
			1.000
			\\
			\cline{3-9}
			
			&
			&
			Moderate
			&
			0.992
			&
			0.873
			&
			1.000
			&
			0.094
			&
			0.160
			&
			1.000
			\\
			\cline{3-9}
			
			&
			&
			Severe
			&
			0.948
			&
			0.860
			&
			1.000
			&
			0.124
			&
			0.180
			&
			1.000
			\\
			\cline{2-9}
			
			
			&
			\multirow{3}{*}{0.75}
			&
			Clean
			&
			0.970
			&
			0.873
			&
			1.000
			&
			0.060
			&
			0.114
			&
			1.000
			\\
			\cline{3-9}
			
			&
			&
			Moderate
			&
			0.956
			&
			0.860
			&
			1.000
			&
			0.079
			&
			0.129
			&
			1.000
			\\
			\cline{3-9}
			
			&
			&
			Severe
			&
			0.941
			&
			0.853
			&
			1.000
			&
			0.105
			&
			0.131
			&
			1.000
			\\
			
			\hline
			
			
			\multirow{9}{*}{200}
			&
			\multirow{3}{*}{0.25}
			&
			Clean
			&
			0.992
			&
			0.873
			&
			1.000
			&
			0.072
			&
			0.220
			&
			1.000
			\\
			\cline{3-9}
			
			&
			&
			Moderate
			&
			0.992
			&
			0.873
			&
			1.000
			&
			0.097
			&
			0.234
			&
			1.000
			\\
			\cline{3-9}
			
			&
			&
			Severe
			&
			1.000
			&
			0.880
			&
			1.000
			&
			0.107
			&
			0.240
			&
			1.000
			\\
			\cline{2-9}
			
			
			&
			\multirow{3}{*}{0.50}
			&
			Clean
			&
			0.985
			&
			0.887
			&
			1.000
			&
			0.038
			&
			0.140
			&
			1.000
			\\
			\cline{3-9}
			
			&
			&
			Moderate
			&
			0.985
			&
			0.887
			&
			1.000
			&
			0.070
			&
			0.174
			&
			1.000
			\\
			\cline{3-9}
			
			&
			&
			Severe
			&
			1.000
			&
			0.893
			&
			1.000
			&
			0.088
			&
			0.174
			&
			1.000
			\\
			\cline{2-9}
			
			
			&
			\multirow{3}{*}{0.75}
			&
			Clean
			&
			0.993
			&
			0.900
			&
			1.000
			&
			0.029
			&
			0.106
			&
			1.000
			\\
			\cline{3-9}
			
			&
			&
			Moderate
			&
			1.000
			&
			0.900
			&
			1.000
			&
			0.067
			&
			0.143
			&
			1.000
			\\
			\cline{3-9}
			
			&
			&
			Severe
			&
			0.978
			&
			0.900
			&
			1.000
			&
			0.064
			&
			0.137
			&
			1.000
			\\
			
			\hline
			
		\end{tabular}
	}
	
\end{table}

The results in Table~\ref{tab:tpr} reveal clear distinctions in the variable selection behavior of the three methods. BOCLR achieves TPR values very close to or exactly equal to 1 across all scenarios, while maintaining FPR values near zero. This indicates that BOCLR successfully identifies all relevant covariates and rarely includes irrelevant ones, demonstrating strong adherence to the principles of parsimony and Occam's razor. In contrast, CLR exhibits TPR values below 0.90 in most cases, meaning that more than 10\% of the relevant variables are missed by the model. This represents a notable shortcoming in variable selection accuracy. The NOR method, on the other hand, yields TPR equal to 1 in all scenarios, but at the cost of FPR equal to 1 as well, meaning that it includes every covariate regardless of relevance. This behavior completely violates the principle of parsimony and defeats the purpose of variable selection. Furthermore, the performance of BOCLR remains remarkably stable across different manipulation levels, indicating that neither moderate nor severe manipulation of the data substantially deteriorates its selection accuracy. This robustness is a direct consequence of the Bertsimas--Sim uncertainty framework, which effectively shields the estimator from adverse perturbations in the covariates. Overall, BOCLR demonstrates superior variable selection performance compared to both CLR and NOR, and its adherence to the principles of sparsity and model simplicity is consistently maintained across all experimental scenarios. 

Having compared the methods from the perspective of variable selection accuracy, we now turn to the second essential component of our evaluation: prediction error analysis. 
Table~\ref{tab:mae-mse-gamma-results} reports the averaged MAE, MSE, and the selected uncertainty budget $\hat{\Gamma}$ for BOCLR across all simulation scenarios. The results show that BOCLR consistently achieves lower prediction errors compared to CLR and NOR, while the selected $\hat{\Gamma}$ values increase systematically with manipulation level, indicating that the robust optimization framework adaptively strengthens protection when more outliers are present. In contrast, CLR and NOR exhibit considerably higher MSE and MAE values, with NOR producing particularly large prediction errors under severe manipulation.

\begin{table}[!htbp]
	\centering
	
	\caption{MAE, MSE, and $\hat{\Gamma}$ values across different simulation scenarios.}
	\label{tab:mae-mse-gamma-results}
	

	\definecolor{mainheader}{gray}{0.80}
	
	\definecolor{boclrheader}{gray}{0.84}
	\definecolor{clrheader}{gray}{0.77}
	\definecolor{norheader}{gray}{0.70}
	
	\definecolor{boclrsubheader}{gray}{0.91}
	\definecolor{clrsubheader}{gray}{0.86}
	\definecolor{norsubheader}{gray}{0.81}
	
	\definecolor{boclrbody}{gray}{0.98}
	\definecolor{clrbody}{gray}{0.95}
	\definecolor{norbody}{gray}{0.92}
	
	\definecolor{gridgray}{gray}{0.68}
	
	{
		\arrayrulecolor{gridgray}
		
		\begin{tabular}{
				|>{\centering\arraybackslash}m{0.60cm}
				|>{\centering\arraybackslash}m{0.70cm}
				|>{\centering\arraybackslash}m{1.65cm}
				|>{\columncolor{boclrbody}\centering\arraybackslash}m{1.10cm}
				|>{\columncolor{boclrbody}\centering\arraybackslash}m{1.10cm}
				|>{\columncolor{boclrbody}\centering\arraybackslash}m{1.00cm}
				|>{\columncolor{clrbody}\centering\arraybackslash}m{1.10cm}
				|>{\columncolor{clrbody}\centering\arraybackslash}m{1.10cm}
				|>{\columncolor{clrbody}\centering\arraybackslash}m{1.00cm}
				|>{\columncolor{norbody}\centering\arraybackslash}m{1.10cm}
				|>{\columncolor{norbody}\centering\arraybackslash}m{1.10cm}
				|>{\columncolor{norbody}\centering\arraybackslash}m{1.00cm}|
			}
			
			\hline
			
			
			\cellcolor{mainheader}
			&
			\cellcolor{mainheader}
			&
			\cellcolor{mainheader}
			&
			\multicolumn{3}{c|}{
				\cellcolor{boclrheader}\textbf{BOCLR}
			}
			&
			\multicolumn{3}{c|}{
				\cellcolor{clrheader}\textbf{CLR}
			}
			&
			\multicolumn{3}{c|}{
				\cellcolor{norheader}\textbf{NOR}
			}
			\\
			
			\cline{4-12}
			
			
			\cellcolor{mainheader}
			\multirow{-2}{*}{\textbf{$n$}}
			&
			\cellcolor{mainheader}
			\multirow{-2}{*}{\textbf{$\rho$}}
			&
			\cellcolor{mainheader}
			\multirow{-2}{*}{\textbf{MP}}
			&
			\cellcolor{boclrsubheader}\textbf{MAE}
			&
			\cellcolor{boclrsubheader}\textbf{MSE}
			&
			\cellcolor{boclrsubheader}\textbf{$\hat{\Gamma}$}
			&
			\cellcolor{clrsubheader}\textbf{MAE}
			&
			\cellcolor{clrsubheader}\textbf{MSE}
			&
			\cellcolor{clrsubheader}\textbf{$\hat{\Gamma}$}
			&
			\cellcolor{norsubheader}\textbf{MAE}
			&
			\cellcolor{norsubheader}\textbf{MSE}
			&
			\cellcolor{norsubheader}\textbf{$\hat{\Gamma}$}
			\\
			
			\hline
			
			
			\multirow{9}{*}{100}
			&
			\multirow{3}{*}{0.25}
			&
			Clean
			&
			0.111
			&
			0.058
			&
			0.895
			&
			0.187
			&
			0.218
			&
			--
			&
			1.149
			&
			18.144
			&
			--
			\\
			\cline{3-12}
			
			&
			&
			Moderate
			&
			0.131
			&
			0.077
			&
			1.035
			&
			0.208
			&
			0.243
			&
			--
			&
			0.982
			&
			12.098
			&
			--
			\\
			\cline{3-12}
			
			&
			&
			Severe
			&
			0.157
			&
			0.126
			&
			1.011
			&
			0.220
			&
			0.262
			&
			--
			&
			0.856
			&
			9.472
			&
			--
			\\
			\cline{2-12}
			
			
			&
			\multirow{3}{*}{0.50}
			&
			Clean
			&
			0.115
			&
			0.083
			&
			1.289
			&
			0.172
			&
			0.199
			&
			--
			&
			1.234
			&
			20.120
			&
			--
			\\
			\cline{3-12}
			
			&
			&
			Moderate
			&
			0.130
			&
			0.097
			&
			0.977
			&
			0.193
			&
			0.231
			&
			--
			&
			1.052
			&
			13.874
			&
			--
			\\
			\cline{3-12}
			
			&
			&
			Severe
			&
			0.169
			&
			0.152
			&
			1.433
			&
			0.216
			&
			0.258
			&
			--
			&
			1.190
			&
			21.118
			&
			--
			\\
			\cline{2-12}
			
			
			&
			\multirow{3}{*}{0.75}
			&
			Clean
			&
			0.126
			&
			0.103
			&
			1.233
			&
			0.182
			&
			0.220
			&
			--
			&
			1.440
			&
			19.352
			&
			--
			\\
			\cline{3-12}
			
			&
			&
			Moderate
			&
			0.166
			&
			0.155
			&
			1.300
			&
			0.215
			&
			0.260
			&
			--
			&
			1.310
			&
			18.272
			&
			--
			\\
			\cline{3-12}
			
			&
			&
			Severe
			&
			0.210
			&
			0.240
			&
			0.411
			&
			0.257
			&
			0.338
			&
			--
			&
			1.096
			&
			14.270
			&
			--
			\\
			
			\hline
			
			
			\multirow{9}{*}{200}
			&
			\multirow{3}{*}{0.25}
			&
			Clean
			&
			0.082
			&
			0.053
			&
			1.057
			&
			0.157
			&
			0.194
			&
			--
			&
			0.902
			&
			14.233
			&
			--
			\\
			\cline{3-12}
			
			&
			&
			Moderate
			&
			0.094
			&
			0.058
			&
			0.886
			&
			0.165
			&
			0.201
			&
			--
			&
			0.815
			&
			14.890
			&
			--
			\\
			\cline{3-12}
			
			&
			&
			Severe
			&
			0.116
			&
			0.086
			&
			0.670
			&
			0.185
			&
			0.225
			&
			--
			&
			0.959
			&
			26.659
			&
			--
			\\
			\cline{2-12}
			
			
			&
			\multirow{3}{*}{0.50}
			&
			Clean
			&
			0.087
			&
			0.061
			&
			1.544
			&
			0.148
			&
			0.180
			&
			--
			&
			0.970
			&
			20.992
			&
			--
			\\
			\cline{3-12}
			
			&
			&
			Moderate
			&
			0.103
			&
			0.070
			&
			0.778
			&
			0.164
			&
			0.186
			&
			--
			&
			0.978
			&
			23.650
			&
			--
			\\
			\cline{3-12}
			
			&
			&
			Severe
			&
			0.128
			&
			0.103
			&
			0.912
			&
			0.184
			&
			0.222
			&
			--
			&
			1.049
			&
			31.071
			&
			--
			\\
			\cline{2-12}
			
			
			&
			\multirow{3}{*}{0.75}
			&
			Clean
			&
			0.102
			&
			0.076
			&
			0.844
			&
			0.155
			&
			0.182
			&
			--
			&
			1.297
			&
			26.191
			&
			--
			\\
			\cline{3-12}
			
			&
			&
			Moderate
			&
			0.130
			&
			0.105
			&
			1.378
			&
			0.185
			&
			0.217
			&
			--
			&
			1.034
			&
			18.532
			&
			--
			\\
			\cline{3-12}
			
			&
			&
			Severe
			&
			0.163
			&
			0.165
			&
			1.011
			&
			0.211
			&
			0.266
			&
			--
			&
			1.170
			&
			37.094
			&
			--
			\\
			
			\hline
			
		\end{tabular}
	}
	
\end{table}

The results in Table~\ref{tab:mae-mse-gamma-results} demonstrate several important patterns. First and foremost, BOCLR consistently achieves substantially lower MAE and MSE values compared to both CLR and NOR across all scenarios, confirming its superior predictive accuracy. This improvement is particularly noteworthy given that BOCLR is built upon the same Cauchy likelihood foundation as CLR, yet the integration of the Bertsimas--Sim uncertainty framework enables more reliable predictions by explicitly accounting for covariate perturbations and outlier effects within the objective function. The performance gap between BOCLR and CLR widens as the manipulation level increases, indicating that the robust optimization mechanism becomes increasingly beneficial when data quality deteriorates.

Second, both MAE and MSE exhibit a slight increasing trend as the correlation level $\rho$ increases from 0.25 to 0.75. This behavior is expected, as higher collinearity among predictors amplifies the contribution of the regularization penalty in the objective function, making coefficient estimation more challenging and consequently affecting prediction accuracy. This effect is also observable, though more subtly, in the variable selection results reported in Table~\ref{tab:tpr}, where CLR shows a more pronounced decline in TPR under higher correlation.

Third, the selected uncertainty budget $\hat{\Gamma}$ for BOCLR varies across scenarios, typically ranging between 0.4 and 1.5, with values generally increasing under moderate to severe manipulation. This adaptive behavior confirms that the optimization framework successfully identifies when stronger robust protection is needed and adjusts the conservatism level accordingly. The fact that $\hat{\Gamma}$ does not simply default to the maximum value across all scenarios demonstrates that the cross-validation procedure effectively balances robustness against nominal performance, avoiding unnecessary over-conservatism when the data are clean.

Fourth, NOR exhibits alarmingly large MSE values, often exceeding those of BOCLR by a factor of 100 or more, particularly under severe manipulation and higher correlation. Such extreme prediction errors render NOR practically unusable in these settings, despite its theoretical foundation for stable distributions. The CLR method, while substantially better than NOR, still produces MSE values that are roughly two to three times larger than those of BOCLR across most scenarios. For instance, under the most challenging scenario ($n=200$, $\rho=0.75$, Severe), BOCLR achieves an MSE of 0.165 and MAE of 0.163, compared to CLR with MSE 0.266 and MAE 0.211, representing a relative improvement of approximately 38\% in MSE and 23\% in MAE. Under the same scenario, NOR yields an MSE of 37.094, which is more than 200 times larger than BOCLR.

Fifth, increasing the sample size from $n=100$ to $n=200$ leads to noticeable improvements in prediction accuracy for all methods, which is consistent with standard asymptotic theory. However, the relative advantage of BOCLR over CLR and NOR remains stable or even slightly increases with larger sample sizes, suggesting that the robust optimization framework enhances efficiency without sacrificing the benefits of additional data.

Overall, the prediction error analysis strongly supports the superiority of BOCLR over both CLR and NOR. The integration of the Bertsimas--Sim uncertainty framework not only improves variable selection accuracy, as demonstrated in the previous subsection, but also yields more precise and reliable predictions across a wide range of data conditions. The adaptive selection of $\hat{\Gamma}$ further enhances the practical utility of the method by automatically tuning the level of robustness to match the observed data quality.

While Table~\ref{tab:mae-mse-gamma-results} provides valuable insights into the average prediction errors, relying solely on mean values may obscure important differences in the distributional behavior of the competing methods. A method with a lower average error but high variability may be less reliable in practice than one with a slightly higher average but more consistent performance. To address this, we complement our analysis with boxplots of the MAE and MSE distributions across all 1000 replications for each scenario. These visualizations allow us to assess not only the central tendency but also the dispersion, skewness, and presence of extreme values in the prediction errors, providing a more complete picture of each method's stability and reliability under different data conditions.

\begin{figure}[!htbp]
\centering
\includegraphics[width=0.90\linewidth,height=0.68\textheight,keepaspectratio]{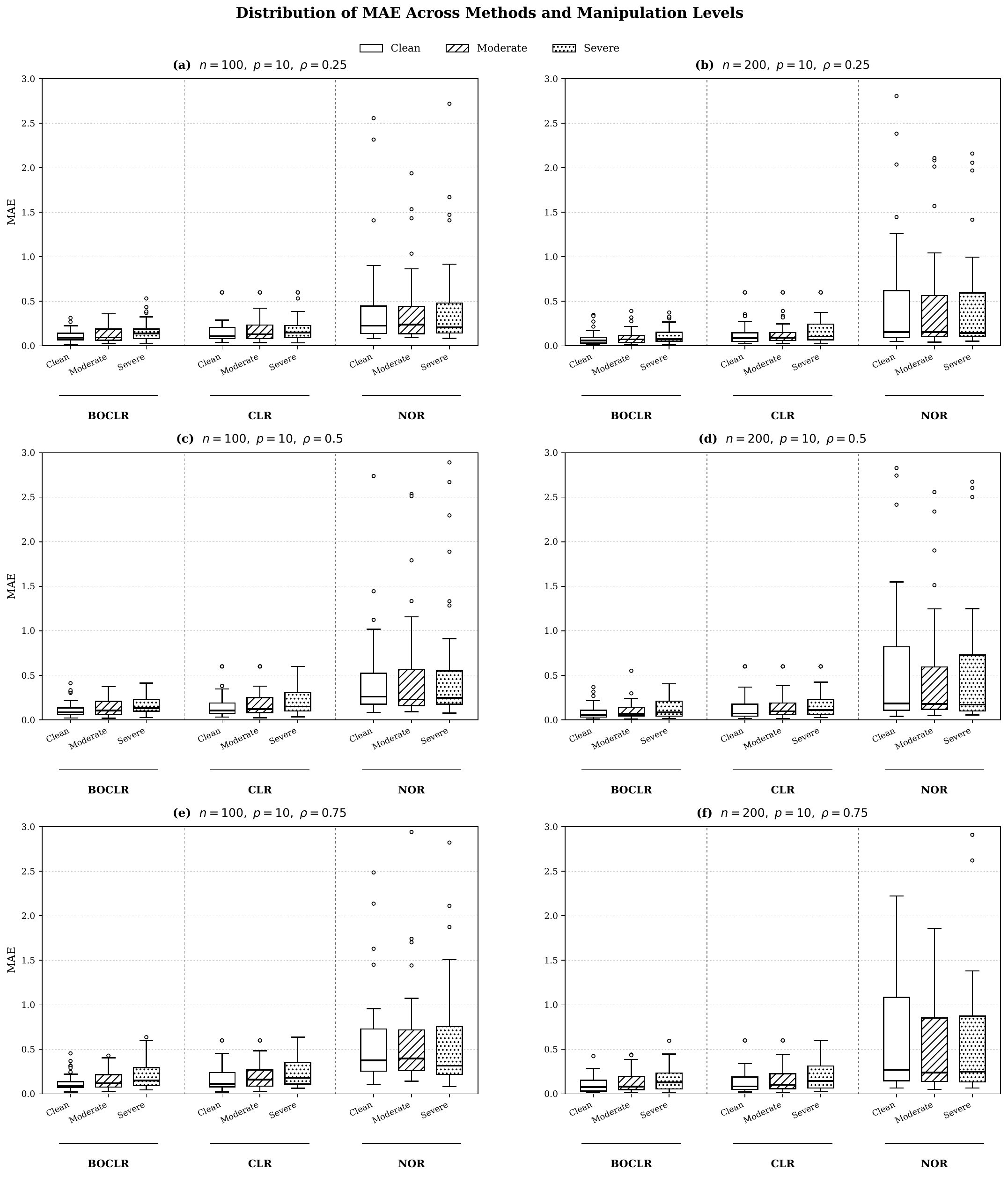}
\caption{Boxplots of MAE distributions over 100 iterations for each scenario. For each combination of $\rho$ and $n$, the three methods are grouped by manipulation level. Boxes show the interquartile range, lines indicate medians, whiskers extend to 1.5 times the interquartile range, and points denote outliers.}
\label{fig:MAE_6panel_boxplots_black_white}
\end{figure}

Figure~\ref{fig:MAE_6panel_boxplots_black_white} displays boxplots of the MAE distributions across all 100 iterations for each scenario, allowing us to assess the variability and stability of prediction errors beyond the average values reported in Table~\ref{tab:mae-mse-gamma-results}.

The results in Figure~\ref{fig:MAE_6panel_boxplots_black_white}, provides the boxplots reveal several important patterns regarding the distribution of MAE. First, as the manipulation level increases from Clean to Severe, the boxes for all methods tend to shift upward, indicating higher prediction errors under more contaminated data. Similarly, increasing the correlation level $\rho$ from 0.25 to 0.75 leads to a slight upward shift in the boxes, reflecting the impact of multicollinearity on prediction accuracy. This pattern is consistent with the average results observed in Table~\ref{tab:mae-mse-gamma-results}. Second, the length of the boxes, representing the interquartile range, also tends to increase with both manipulation and correlation, suggesting that prediction errors become more variable under more challenging data conditions.

Comparing the three methods, it is evident that NOR produces substantially larger MAE values than both BOCLR and CLR across all scenarios, with boxes located far above zero and often extending to extreme values. This indicates that NOR is highly sensitive to manipulation and multicollinearity, making it unreliable in practice. The main competition, therefore, lies between BOCLR and CLR. In every single panel and across all manipulation levels, BOCLR consistently exhibits boxes that are located closer to zero and have shorter interquartile ranges compared to CLR. This means that BOCLR not only achieves lower average prediction errors, as shown in Table~\ref{tab:mae-mse-gamma-results}, but also produces more consistent and stable predictions across replications. Even under severe manipulation, where the data are heavily contaminated, BOCLR maintains its advantage, with its boxes remaining compact and near zero. This stability is a direct consequence of the Bertsimas--Sim uncertainty framework, which effectively shields the estimator from adverse perturbations in the covariates and ensures reliable performance regardless of the data quality. In contrast, CLR shows wider boxes and greater dispersion, particularly under severe manipulation, indicating that the classical Cauchy LASSO approach, while robust to heavy-tailed errors, is less capable of handling covariate uncertainty and outliers simultaneously.

\begin{figure}[!htbp]
	\centering
	\includegraphics[width=0.90\linewidth,height=0.68\textheight,keepaspectratio]{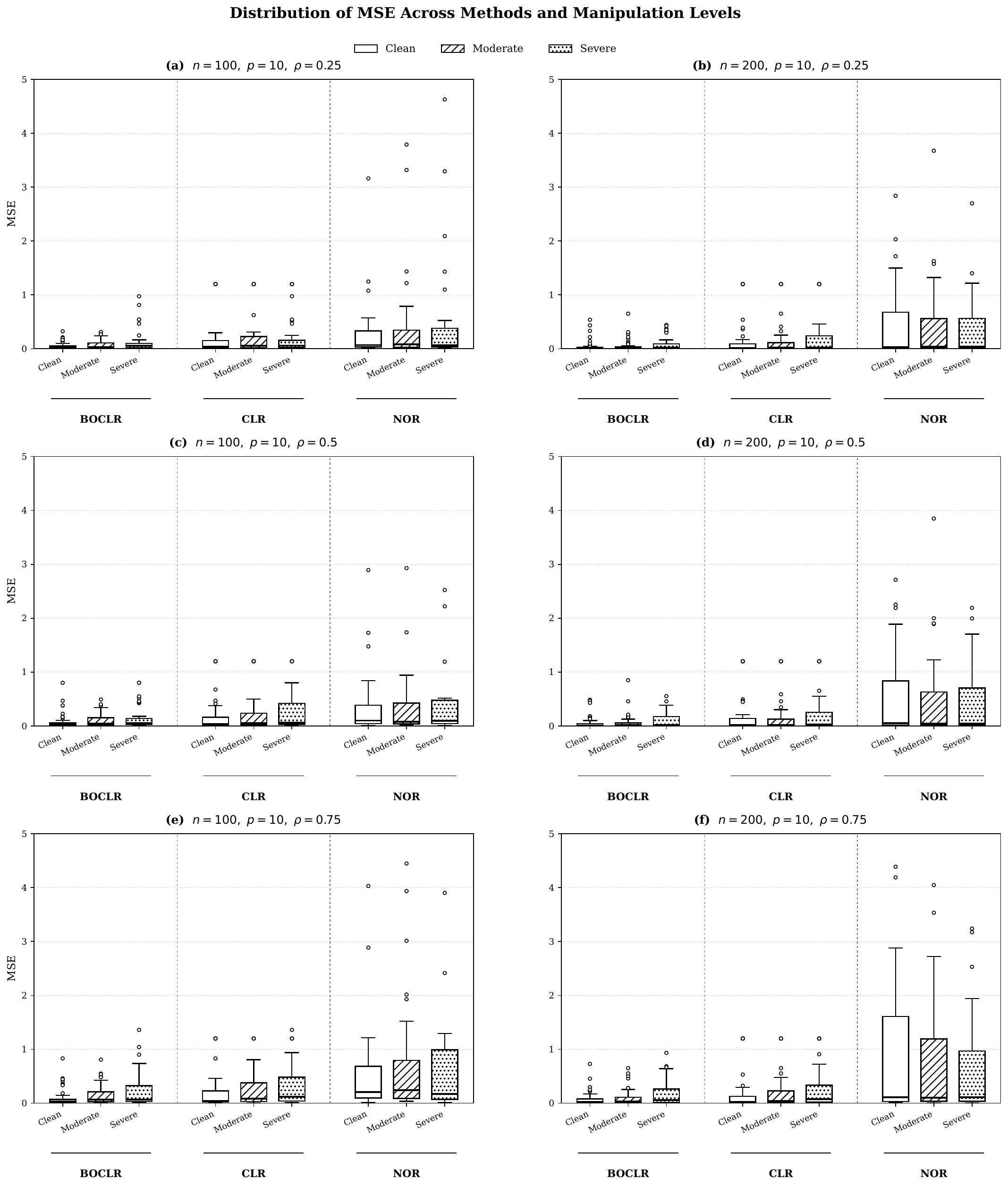}
	\caption{Boxplots of MSE distributions over 100 iterations for each scenario. For each combination of $\rho$ and $n$, the three methods are grouped by manipulation level. Boxes show the interquartile range, lines indicate medians, whiskers extend to 1.5 times the interquartile range, and points denote outliers.}
	\label{fig:MSE_6panel_boxplots_black_white}
\end{figure}

Figure~\ref{fig:MSE_6panel_boxplots_black_white} presents the boxplots of MSE distributions across all iterations. The results are entirely consistent with those observed for MAE, further confirming the superior performance of BOCLR. Due to the squared nature of the MSE, the dispersion of the boxes appears slightly larger than in the MAE plots, which is expected. However, the key message remains unchanged: across all scenarios, BOCLR consistently exhibits boxes located closer to zero with notably shorter interquartile ranges compared to both CLR and NOR. This indicates that BOCLR not only achieves lower average prediction errors but also maintains greater stability and reliability across replications. In contrast, NOR shows extremely large MSE values with wide dispersion, while CLR, although performing better than NOR, still exhibits greater variability and higher central tendency than BOCLR. These findings reinforce the conclusion that the integration of the Bertsimas--Sim uncertainty framework into the Cauchy LASSO regression significantly enhances both accuracy and robustness, even under severe manipulation and high collinearity.

To summarize, the simulation study compared the proposed BOCLR method with two competing approaches: the classical Cauchy LASSO Regression (CLR) and the NOR method. The comparison was carried out across nine experimental scenarios with different correlation levels (\(\rho = 0.25, 0.5, 0.75\)), sample sizes (\(n = 100, 200\)), and manipulation levels (Clean, Moderate, Severe). Two sets of criteria were used for evaluation: (1) variable selection accuracy, measured by True Positive Rate (TPR) and False Positive Rate (FPR); and (2) prediction accuracy, measured by Mean Squared Error (MSE) and Mean Absolute Error (MAE) on test data. The results consistently showed that BOCLR outperforms both CLR and NOR in all scenarios. For variable selection, BOCLR achieves TPR values close to or equal to 1, while keeping FPR values near zero, which indicates strong adherence to the principle of parsimony. In contrast, CLR often has TPR below 0.90, meaning it misses more than 10\% of the relevant variables, while NOR selects all covariates regardless of relevance, which completely goes against the idea of sparsity. In terms of prediction, BOCLR gives the lowest MAE and MSE values, with errors much smaller than those of CLR and NOR. The selected uncertainty budget \(\hat{\Gamma}\) increases as manipulation becomes more severe, showing that the robust optimization framework adaptively provides more protection when needed. Boxplot analyses also show that BOCLR not only has lower average errors but also much less variability, which means it is more stable and reliable across replications. Having seen the strong performance of BOCLR in simulations, we now move to real-world data to check how well it works in practice.

\FloatBarrier
\subsection{Real Data Analysis}
In this subsection, we evaluate the performance of the proposed \textsc{BOCLR} method on two real-world datasets to assess its practical utility and generalizability. The first dataset is the Real Estate Valuation dataset\footnote{Available at \url{https://archive.ics.uci.edu/dataset/477/real+estate+valuation+data+set}} collected from Sindian Dist., New Taipei City, Taiwan, originally introduced by \citet{yeh2018building}. This dataset contains 414 observations with 6 covariates, including transaction date, house age, distance to the nearest MRT station, number of convenience stores, latitude, and longitude. The response variable is the house price of unit area (10000 New Taiwan Dollar/Ping). The second dataset is the Forest Fires dataset\footnote{Available at \url{https://archive.ics.uci.edu/dataset/162/forest+fires}} collected from the northeast region of Portugal, originally described by \citet{cortez2007data}. This dataset contains 517 observations with 9 covariates, including meteorological and spatial variables. Following the approach of \citet{ghatari2024cauchy}, we take the logarithmic transform of the burned area (called LBAF) as the response variable to address its heavy-tailed nature. Both datasets exhibit heavy-tailed and skewed responses, making them suitable benchmarks for evaluating robust regression methods under non-Gaussian conditions. For each dataset, we randomly split the data into training ($75\%$) and test ($25\%$) sets, apply \textsc{BOCLR}, \textsc{Clr}, and \textsc{Nor} to the training data, and evaluate their prediction performance on the test set using MSE and MAE. For \textsc{BOCLR}, the uncertainty budget $\Gamma$ is selected via cross-validation from the grid $\{0, 0.5, 1, 2, 3, 4\}$, while the regularization parameter $\lambda$ is selected using the BIC criterion as described in Section~3.5. For \textsc{Clr} and \textsc{Nor}, we follow the original authors' recommendations for parameter selection.

\begin{table}[!htbp]
	\centering
	\caption{Performance comparison on real-world datasets.}
	\label{tab:real_data_results}

	\definecolor{headergray}{gray}{0.80}
	\definecolor{subheadergray}{gray}{0.88}
	\definecolor{bodygray}{gray}{0.96}
	\definecolor{gridgray}{gray}{0.68}
	
	{
		\arrayrulecolor{gridgray}
		
		\begin{tabular}{
				|>{\centering\arraybackslash}m{2.2cm}
				|>{\columncolor{bodygray}\centering\arraybackslash}m{1.6cm}
				|>{\columncolor{bodygray}\centering\arraybackslash}m{1.6cm}
				|>{\columncolor{bodygray}\centering\arraybackslash}m{1.6cm}
				|>{\columncolor{bodygray}\centering\arraybackslash}m{2.55cm}|
			}
			\hline
			\cellcolor{headergray}\textbf{Dataset}
			&
			\cellcolor{headergray}\textbf{Method}
			&
			\cellcolor{headergray}\textbf{MSE}
			&
			\cellcolor{headergray}\textbf{MAE}
			&
			\cellcolor{headergray}\textbf{Selected Covariates}
			\\
			\hline
			
			\multirow{3}{*}{Forest Fires}
			&
			BOCLR
			&
			667.848
			&
			7.2
			&
			2
			\\
			\cline{2-5}
			&
			CLR
			&
			671.848
			&
			8.403
			&
			2
			\\
			\cline{2-5}
			&
			NOR
			&
			674.423
			&
			8.496
			&
			10
			\\
			\hline
			
			\multirow{3}{*}{Real Estate}
			&
			BOCLR
			&
			52.659
			&
			5.119
			&
			5
			\\
			\cline{2-5}
			&
			CLR
			&
			53.655
			&
			5.167
			&
			6
			\\
			\cline{2-5}
			&
			NOR
			&
			53.796
			&
			5.142
			&
			6
			\\
			\hline
		\end{tabular}
	}
\end{table}

The results in Table~\ref{tab:real_data_results} demonstrate that \textsc{BOCLR} provides the best overall performance on both real-world datasets. For the Forest Fires dataset, it achieves the lowest MSE and MAE values while selecting only two covariates, whereas \textsc{NOR} retains all ten covariates without improving prediction accuracy. Similarly, for the Real Estate dataset, \textsc{BOCLR} obtains the lowest prediction errors and selects five covariates, compared with six selected by both competing methods. These findings show that \textsc{BOCLR} consistently produces more accurate predictions while maintaining a simpler and more interpretable model. Overall, the real-data results confirm that combining the Cauchy loss with the Bertsimas--Sim uncertainty framework provides an effective balance between predictive accuracy, robustness, and sparsity.

\FloatBarrier
\section*{Conclusion}

This paper introduced the Bertsimas--Sim Optimized Cauchy Lasso Regression, denoted by \textsc{BOCLR}, as a robust and sparse regression framework for data affected by heavy-tailed response errors and uncertainty in the covariates. The proposed method combines the Cauchy likelihood, which limits the influence of extreme response observations, with the Bertsimas--Sim budgeted uncertainty framework, which protects coefficient estimation against bounded perturbations in the design matrix. An exact worst-case representation of the robust Cauchy loss was derived, followed by a dual reformulation that converts the original min--max problem into an equivalent single-level optimization model. The resulting formulation preserves the variable-selection property of the LASSO while providing an explicit and adjustable mechanism for balancing nominal fit and robustness. In particular, the model reduces to the nominal Cauchy LASSO formulation when the uncertainty budget is zero.

The numerical results provide consistent empirical support for the proposed approach. Across the considered sample sizes, correlation structures, and manipulation levels, \textsc{BOCLR} achieved true positive rates close to one while maintaining substantially lower false positive rates than the competing methods. It also produced the lowest MAE and MSE values in the simulation experiments, with its advantage becoming particularly relevant when the covariates were contaminated or strongly correlated. The variation of the selected uncertainty budget across the experimental settings further indicates that the model can adjust its degree of protection rather than imposing the maximum level of conservatism in every case.

The real-data applications lead to the same results. On both the Forest Fires and Real Estate datasets, \textsc{BOCLR} obtained the lowest test-set prediction errors while selecting the same number or fewer covariates than \textsc{CLR} and \textsc{NOR}. These results indicate that the improved predictive performance was not achieved by constructing unnecessarily complex models. Instead, \textsc{BOCLR} provided a favorable balance among predictive accuracy, robustness, sparsity, and interpretability. Nevertheless, these empirical findings should be understood within the settings examined in this study rather than as evidence of universal superiority over all robust regression procedures.

Several directions remain open for future research. The present formulation assumes row-wise, bounded, and separable uncertainty in the covariates, and its performance may depend on the specification of the deviation bounds and the uncertainty budget. Developing data-driven procedures for calibrating these quantities would therefore strengthen the practical applicability of the method. Further work could also establish consistency, variable-selection guarantees, finite-sample error bounds, and asymptotic properties for the proposed estimator. Overall, \textsc{BOCLR} offers a promising connection between robust optimization and sparse regression, providing a flexible framework for reliable modeling when heavy-tailed responses and uncertain covariates occur simultaneously.

\end{document}